\documentclass{fairmeta}
\usepackage{amsmath,amsfonts,bm}

\def\eqref#1{equation~\ref{#1}}
\def\1{\bm{1}}

\DeclareMathAlphabet{\mathsfit}{\encodingdefault}{\sfdefault}{m}{sl}
\SetMathAlphabet{\mathsfit}{bold}{\encodingdefault}{\sfdefault}{bx}{n}

\hypersetup{pdftitle={DECAF: Cost-based Dynamic Agentic Planning under~Budget~Constraints},pdfauthor={Seongyun Lee, Gangwoo Kim, Cagatay Demiralp, Suvodeep Majumder, Konstantinos Kanellis, Song Feng}}
\begin{document}
\title{DECAF: Cost-based Dynamic Agentic Planning under~Budget~Constraints}
\author[1,*]{Seongyun Lee}
\author[2]{Gangwoo Kim}
\author[2]{\c{C}a\u{g}atay Demiralp}
\author[2]{Suvodeep Majumder}
\author[2]{Konstantinos Kanellis}
\author[2]{Song Feng}
\affiliation[1]{KAIST AI}
\affiliation[2]{Amazon}
\contribution[*]{Work done during an internship at Amazon.}
\abstract{Searching for a cheaper plan can consume the budget needed to execute it. DECAF coordinates three decisions on a plan graph under one budget. It reserves funds for execution before expanding the graph, prices feasible paths, and requests repairs when progress falls sufficiently short of predictions. On five benchmarks, we compare DECAF with baselines selected under equal tuning budgets. Controllers see only public tasks, observations and their own histories, and we charge every online call. DECAF spends $15$--$22\%$ less, with native success gains of $0.8$--$3.0$ percentage points on four benchmarks and a tie on the fifth. A separate uncapped comparison against fixed-breadth TAPE yields a larger mean accuracy gain of $4.2$ points at $0.65$ times its token cost. Replaying 100 AppWorld decisions shows why selective repair can help. Replanning raises success by $12$ points where DECAF requests it and by only one point where it continues.}
\metadata[Conference]{ICLR 2027}
\correspondence{\email{seongyun@kaist.ac.kr}}
\metadata[Project]{\href{https://sylee0520.github.io/DECAF/}{sylee0520.github.io/DECAF/}}
\maketitle
\section{Introduction}
Before an agent can pay a roommate half the monthly electricity bill, it must locate the bill, verify the amount and identify the recipient. Simulating another plan might reveal a cheaper way to retrieve the bill, yet the simulation consumes some of the budget needed to complete the payment. A spending cap alone gives the agent no guidance on when to stop searching.

Language model agents can simulate a tool call before deciding whether to make it \citep{yao2023react,yao2023tot,hao2023rap,zhou2024lats}. TAPE \citep{jeong2026tape} already predicts action costs, chooses a path subject to the remaining budget and checks for budget mismatches during execution. Even a planner that finds the best affordable path on a given graph faces a prior question. How much should it spend to construct that graph?

\begin{figure}[!t]
\centering
\includegraphics[width=\textwidth]{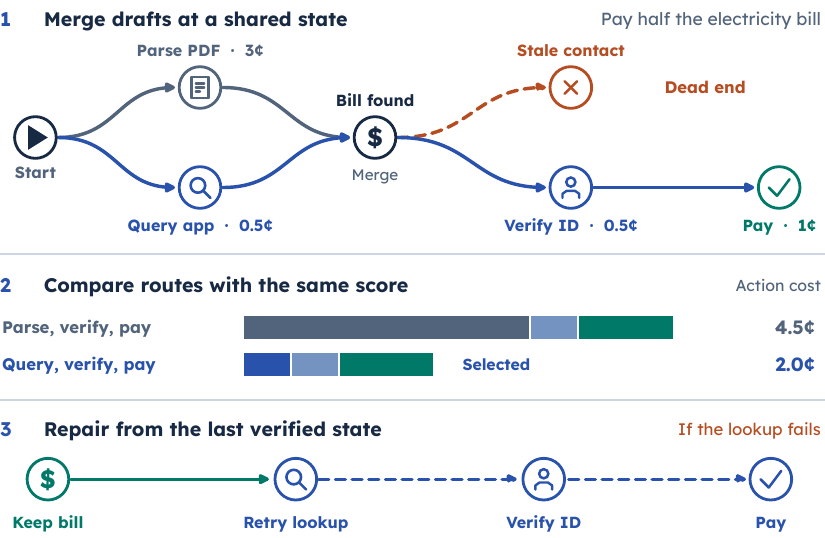}
\caption{\textbf{Two drafts can yield two feasible routes even when one draft fails.} In this illustrative AppWorld task, the first draft parses the bill but uses a stale contact. The second queries the app and verifies the recipient. Merging at the same bill lets either prefix use the verified suffix. The bars use action prices from Table~\ref{tab:action_cost}, excluding planning tokens. Dashed blue arrows show a possible repair if verification fails during execution.}
\label{fig:cycle}
\end{figure}

We introduce \textbf{DECAF}, a policy for allocating computation on a plan graph (Figure~\ref{fig:cycle}). The agent can stop drafting as soon as it has an affordable route. It can also stop earlier if another draft would consume its execution reserve. Among feasible paths it trades predicted progress against cost. A cheaper path leaves room for a later repair, but only a sufficiently large shortfall or a hard failure prompts the agent to reconsider. The graph and constrained search follow TAPE. Our contribution is the joint policy for acquiring candidates, choosing a route and buying another round of planning.

We test whether the policy saves money when competitors can tune their own controls, every online computation incurs a charge and the evaluator stays outside the loop. The most consistent result is lower spending. Across five benchmarks the mean success difference is $1.38$ percentage points. On MCP-Universe, both methods solve $56.8\%$ of tasks, yet DECAF spends $22\%$ less. We then isolate decisions at two points in a run. Holding the graph fixed exposes cases where cheaper paths sacrifice accuracy. Holding the execution state fixed reveals when buying another plan improves the outcome.
\section{Related Work}
\paragraph{Planning and adaptive computation.}
Search and simulation let agents compare alternative trajectories \citep{yao2023tot,besta2024got,zhou2024lats,hao2023rap}. Feedback can guide revisions to a plan \citep{shinn2023reflexion,sun2023adaplanner}, and search policies can adapt the computation spent exploring alternatives \citep{wang2024litesearch,inoue2025abmcts}. A related literature allocates inference effort by problem difficulty \citep{snell2024scaling,muennighoff2025s1,aggarwal2025l1,han2024tale,shen2025dast} or stops sampling based on confidence \citep{aggarwal2023adaptive,li2024esc,fu2024certaindex}. In a multi-step task, the agent also incurs costs after it stops sampling. We adopt TAPE's plan graph \citep{jeong2026tape} and use the cost of completing a route to inform when to stop drafting.

\paragraph{Cost-aware decisions.}
Model cascades and routers allocate spending across queries \citep{chen2023frugalgpt,ong2024routellm,ding2024hybrid,aggarwal2024automix}. Within a task, an agent can adapt search to its budget \citep{liu2025bats,li2026bavt} or escalate to a more capable model \citep{lee2025steer,zheng2024budget}. Classical planning also weighs the value of goals against action costs \citep{keyder2009soft,smith2004choosing,boutilier1999decision}. DECAF applies a common cost scale to both the actions in a plan and the computations that generate or revise it.

\section{Method}
\label{sec:method}
\subsection{A shared task budget}
\label{subsec:overview}
The operator sets a spending limit before the task begins. Let $B$ denote the balance after deducting the cost of model calls and actions so far. The agent faces three decisions at different times (Figure~\ref{fig:cycle}). It first decides whether to buy another draft, then which route to execute, and finally whether to repair a route after observing a mismatch. A draft describes a simulated trajectory. Only the selected actions change the environment.

\paragraph{What counts against the balance?}
Let $B_0$ be the initial cap. At a decision point $t$, let $D_t$ be the cumulative charge for deliberation, including drafts, simulations and revisions, and let $A_t$ be the cumulative charge for actions already executed. With each charge recorded once, the available balance is
\[
 B_t=B_0-D_t-A_t.
\]
Here $D_t$ covers deliberation and $A_t$ covers execution. A discarded simulation still costs tokens. A simulated tool call incurs a tool fee only on execution. We write $B=B_t$, reserve $r$ for the final response and denote the available execution budget by $b=B-r$. Section~\ref{sec:experiments} specifies which events each experiment charges.

\subsection{Stage 1. Building the plan graph}
\label{subsec:stage-build}
The agent uses the same language model to draft action sequences, simulate their effects and label the resulting states. As in TAPE \citep{jeong2026tape}, it merges states that agree on task-relevant attributes. Examples include the agent's location and held objects in ALFWorld, resolved entities in MuSiQue and completed subgoals in AppWorld. A merge can connect the prefix of one draft to the suffix of another. We reject a merge if it would create a cycle, keeping the graph acyclic.

The simulator maps doomed, uncertain and promising states to $0$, $0.5$ and $1$. The controller can also use visible progress, such as boxes on targets in Sokoban. A simulated goal is a prediction that can be wrong. Merging and validation use the information available to the controller in each protocol.

\paragraph{Pricing a proposal before validation.}
A draft can list all the actions needed to pay a bill even if simulation later reveals a stale contact. This distinction lets us price execution before finding a valid route. Let $\mathcal D$ contain proposals with a complete action list from the current state and let $C(p)$ sum the forecast prices of those actions. The reserve is
\[
\widehat C_{\rm finish}=\begin{cases}
\min_{p\in\mathcal D} C(p) & \mathcal D\ne\emptyset,\\
c_{\rm fallback} & \mathcal D=\emptyset .
\end{cases}
\qquad
\widehat c_{\rm build}+\widehat C_{\rm finish}+r\le B .
\]
The inequality is the test for buying another draft. We calibrate the fallback on held-out development runs. We use it only when no proposal is complete. An expensive complete proposal retains its estimated price even if it exceeds the balance. Cost overruns can still exhaust this reserve.

\paragraph{When to commit.}
DECAF starts with one draft and adds one at a time, conditioning on prior attempts, up to $M_{\max}=8$. It stops at the first graph with a simulated goal path costing at most $b$. Otherwise it expands only if the test above passes and the draft limit permits. With neither a feasible path nor another admissible draft it returns the available best-effort response with a no-feasible-plan status. The task evaluator scores the response. For example, a complete route priced at six cents blocks a one-cent draft with only five cents left after reserving the response. Substituting a cheaper fallback in this case would allow the agent to spend money already needed to act. Escalation requires no difficulty annotation.
\paragraph{How a failed draft can still help.}
In Figure~\ref{fig:cycle}, a simulated payment fails because the planner uses a stale contact. The step that located the bill remains useful. A second draft obtains the same bill by querying an app and finds a way to verify the recipient. If the two drafts agree on the billing period, account and amount, the merged graph can reuse the verification step after either lookup. Matching on the amount alone would risk connecting a bill from a different account to the payment. This example illustrates why the state attributes used for merging matter even when the action prices are exact.

\subsection{Stage 2. Selecting a feasible path}
\label{subsec:stage-select}
Let $\mathcal P$ contain the start-to-goal paths in the current graph. For a path $p=(v_1,\ldots,v_k)$, write $C(p)=\sum_{\ell=1}^k c(a_{v_\ell})$ for its action cost and $s(v_\ell)$ for the score at depth $\ell$. DECAF chooses
\[
 p^\star \in \arg\max_{p\in\mathcal P:\, C(p)\le b}
 \left[\sum_{\ell=1}^{|p|}\gamma^{\ell-1}s(v_\ell)-\lambda_{\$}C(p)\right].
\]
The hard constraint excludes unaffordable paths. The penalty still distinguishes affordable ones. For example, an additional reranking call on MuSiQue must improve the discounted score by more than its price times $\lambda_{\$}$ to yield a strict improvement. When actions have equal unit prices, the cost term depends only on path length. We discount scores by $\gamma=0.5$ and charge each action in full. Appendix~\ref{app:ilp} gives the integer program. Optimality is relative to the simulated graph, its scores and its prices.

\paragraph{When does the penalty change the choice?}
Let $S(p)$ denote the discounted score in the objective. For two feasible routes with $C(p_h)>C(p_l)$, the more expensive route strictly improves the objective precisely when
\[
 S(p_h)-S(p_l) > \lambda_{\$}\big[C(p_h)-C(p_l)\big].
\]
In Figure~\ref{fig:cycle}, the two lookups cost $3.0$ and $0.5$ cents. Verification and payment add $1.5$ cents to either route. For an execution budget between $2.0$ and $4.5$ cents, excluding the upper endpoint, only the app query fits. At $4.5$ cents or more, both fit. With equal scores, the query still wins, leaving an extra $2.5$ cents for subsequent actions. For the PDF route to win, its score advantage must exceed the price of that difference in the units of the objective.

\paragraph{Solving on the graph.}
We index a node by its depth so that two prefixes of different lengths can reach the same state with different discount factors. Binary variables mark the chosen node at each depth and the edges connecting consecutive nodes. A unit of flow starts at the current state, follows one branch at a time and terminates at a goal. The budget constraint sums charges along that flow. With depth bound $L$, this representation uses at most $L|V|$ node indicators and $(L-1)|E|$ edge indicators. It avoids listing all combinations of prefixes and suffixes explicitly. We solve the integer program with CBC (Appendix~\ref{app:ilp}).

\subsection{Stage 3. Executing and repairing the plan}
\label{subsec:stage-execute}
After every action, the agent compares observed progress with the simulation. Let $q$ measure progress on $[0,1]$ and define the shortfall
\[
 d=\max\{0,q(\text{predicted state})-q(\text{observed state})\}.
\]
Small deviations may leave the route useful. Following the idea that deliberation has a cost \citep{russell1991principles,hansen2001monitoring}, we use the shortfall as a proxy for the value of reconsidering the plan. A mismatch triggers a repair request when
\[
 d\ge\delta_{\min}\qquad\text{and}\qquad
 d>\lambda_{\$}c_{\text{replan}}+\mathrm{slack}.
\]
An action failure or a suffix costing more than $b$ requests a repair independently of $d$. Every request passes through Stage~1's affordability test. If admitted, the agent retains verified work and rebuilds from the observed state. Reusing a suffix requires a fresh check of validity and affordability. If neither option is available, the same best-effort rule applies.

\paragraph{What the gate estimates.}
The shortfall measures how far a prediction missed. It does not predict the improvement from replanning. We set $\delta_{\min}=0.15$ and $\mathrm{slack}=0.05$ and measure the mean construction cost $c_{\rm replan}$ on development runs. When a rebuild costs one tenth of the benchmark reference cost, a shortfall of $0.25$ requests repair and $0.10$ permits continuation, assuming the action succeeded and the suffix is affordable. The cutoff stays fixed within a benchmark. Section~\ref{sec:audit} tests this proxy with paired continuations.

\section{What survives a common evaluation protocol?}
\label{sec:experiments}
\subsection{Online information, accounting and tuning}
We evaluate multi-application tool use on AppWorld \citep{trivedi2024appworld}, household tasks on ALFWorld \citep{shridhar2021alfworld}, puzzle solving on Sokoban \citep{weber2017sokoban}, multi-hop question answering on MuSiQue \citep{trivedi2022musique} and financial analysis on MCP-Universe \citep{luo2025mcpuniverse}. We compare seven planners spanning single trajectories, tree search and plan graphs (Appendix~\ref{app:baselines}). We use two protocols because a controller's access to progress signals and its cost of acquiring them can change both its decisions and its measured efficiency.

\paragraph{Primary comparison.}
All methods receive the same task instructions, permitted tool observations and access to their own plans and execution history. Public goals, including visible Sokoban targets, remain available. Reference answers, hidden success criteria, graded success and evaluator outputs cannot enter scoring, merging, goal detection, progress estimation or stopping. When progress is unobservable the planner uses its ordinal estimate. Native evaluation occurs after termination.

We use a common backbone and tools, match actual spending limits across methods and charge all online calls, including simulation, scoring, progress checks, gating and execution. Each method gets the same development tasks, up to 12 configurations including its published default, and the same maximum tuning spend. We tune only native controls, retaining TAPE's budget mechanisms. We rank configurations by success under the development cap, breaking ties by lower spend, and freeze the configuration and comparator for each benchmark before testing.
\begin{table}[!htbp]
\centering\small
\caption{\textbf{Fully charged evaluation with no evaluator feedback.} Five paired repetitions. Success is native task success (\%). Spend is actual DECAF expenditure divided by that of the development-selected comparator in each row. The final column shows the corresponding saving.}
\label{tab:primary}
\begin{tabular}{llrrrrr}
\toprule
Benchmark & Comparator & Baseline & DECAF & Gain (pp) & Spend & Saved \\
\midrule
ALFWorld & TAPE &90.5&92.0&$+1.5$&0.85&15\%\\
Sokoban & CATS &55.8&56.6&$+0.8$&0.82&18\%\\
MuSiQue & BAVT &54.2&55.8&$+1.6$&0.84&16\%\\
MCP-Universe & TAPE &56.8&56.8&$0.0$&0.78&22\%\\
AppWorld & TAPE &72.5&75.5&$+3.0$&0.82&18\%\\
\bottomrule
\end{tabular}
\end{table}

\paragraph{A smaller success gap.}
Table~\ref{tab:primary} gives equal-weight mean success rates of $67.34\%$ for DECAF and $65.96\%$ for the selected baselines. The largest saving occurs on the one benchmark with no success gain. We report descriptive differences because the aggregates do not include paired uncertainty estimates. The ratios compare spending within each benchmark and cannot recover a pooled dollar saving.

\subsection{How costly are prediction errors?}
A planner must forecast the price of a call before it knows the length of its output. We fit a predictor on held-out calls using action type, model tier and available context. An online version updates after each completed call and resets between tasks. Both planners receive the same predictor specification and the same noise process. We perturb only forecasts with mean-one multiplicative noise (coefficient of variation $0.5$). The meter continues to charge realized token use and actual tool fees, including all online progress estimation.
\begin{table}[!htbp]
\centering\small
\caption{\textbf{Forecasts change, the meter stays fixed.} Five repetitions per task at matched actual-cost caps. Each block reports accuracy (\%) and DECAF spend relative to budget-aware TAPE.}
\label{tab:forecast}
\begin{tabular}{lrrrrrr}
\toprule
&\multicolumn{3}{c}{AppWorld}&\multicolumn{3}{c}{MuSiQue}\\
\cmidrule(lr){2-4}\cmidrule(lr){5-7}
Forecast & TAPE & DECAF & Ratio & TAPE & DECAF & Ratio\\
\midrule
Held-out &70.0&74.0&0.80&52.0&55.5&0.82\\
Online &70.5&75.0&0.78&52.0&56.0&0.80\\
Online with noise &69.5&72.5&0.86&51.5&54.0&0.88\\
\bottomrule
\end{tabular}
\end{table}

In Table~\ref{tab:forecast}, noisy forecasts shrink the savings from $22\%$ to $14\%$ on AppWorld and from $20\%$ to $12\%$ on MuSiQue relative to clean online forecasts. Accuracy still exceeds TAPE by $3.0$ and $2.5$ points, respectively. These tests address random forecast errors. A predictor that systematically underprices long outputs could exhaust the reserve more often.

\subsection{Can an outer planner improve a coding agent?}
We give the same Codex executor to TAPE and DECAF on a fixed subset of 100 SWE-bench Verified tasks \citep{sweverified}. A controller can request a bounded subtask such as running a named test. It receives the patch, test outcomes and measured usage, debits the cost and decides whether to continue. The controller operates between invocations. It cannot interrupt each internal tool call at the exact budget boundary.

\begin{table}[!htbp]
\centering\small
\caption{\textbf{Coding tasks with a shared executor.} Three runs per task. Cost includes controller and executor inference, relative to native Codex. Budget-limited termination is a separate outcome from test success.}
\label{tab:codex}
\begin{tabular}{lrrr}
\toprule
Configuration & Success (\%) & Cost ratio & Budget-limited (\%)\\
\midrule
Native Codex &50.0&1.00&18.0\\
Budget-aware TAPE $+$ Codex &53.0&1.08&14.0\\
DECAF $+$ Codex &56.0&0.84&8.0\\
\bottomrule
\end{tabular}
\end{table}

Relative to TAPE with the same executor, DECAF gains three points and spends $1-0.84/1.08=22.2\%$ less (Table~\ref{tab:codex}). We fix the Codex version, executor model, repository state, tools and available tests. Both controllers share an action abstraction and backbone. A common inference cap comes from held-out tasks. Candidate executions use isolated repositories and count toward spend. Evaluation tests remain hidden until scoring. The subset supports a comparison of controllers on these tasks, with no claim about the full benchmark.

\section{Separating the effects of budget and measurement}
\subsection{Uncapped token expenditure}
\label{subsec:main-results}
The original runs use Claude Fable~5 and fixed search settings. The controller can use judge progress on AppWorld and MuSiQue and graded progress on MCP-Universe. Progress calls are uncharged. Ambiguous final answers receive a second check (Appendix~\ref{app:judge}). These runs measure token expenditure at the specified rates, while a separate in-task ledger governs any cap. They help diagnose planner behavior but cannot establish performance without evaluator access.
\begin{figure}[!t]
\centering
\includegraphics[width=\textwidth]{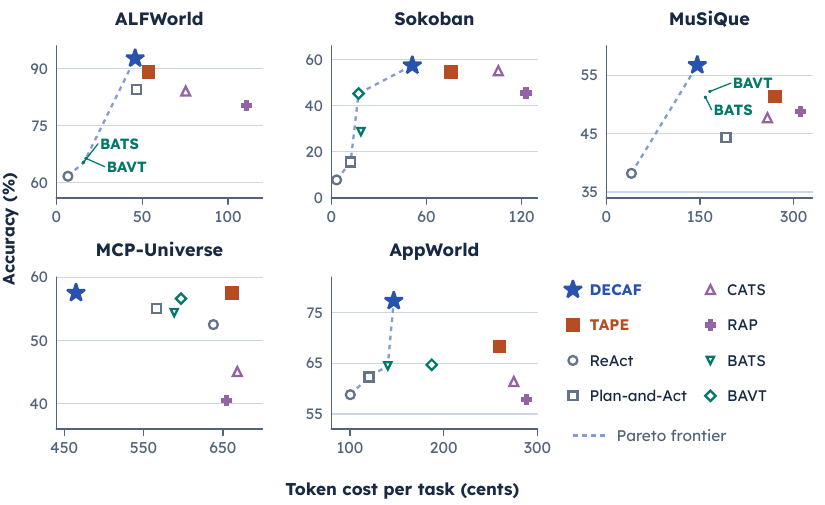}
\caption{\textbf{Uncapped cost and accuracy.} Each point represents one planner from Table~\ref{tab:main}. The dashed lines connect nondominated observations in order of increasing cost. On MCP-Universe, DECAF is the sole nondominated point. Axis ranges vary by benchmark.}
\label{fig:frontier}
\end{figure}
Removing the cap separates the cost of planning from failures caused by a hard stop. DECAF achieves the highest accuracy on four benchmarks and ties TAPE on MCP-Universe (Table~\ref{tab:main}). Relative to TAPE, the five accuracy differences are $3.6$, $2.8$, $5.4$, $0.0$ and $9.0$ percentage points in column order. Their arithmetic mean is $4.16$ points. Dividing the mean token cost of DECAF by that of TAPE, weighting each benchmark equally in both means, gives $854.3/1320.3\approx0.65$.

The $4.16$-point contrast uses TAPE everywhere. Even within these runs, choosing the most accurate baseline per task family reduces the gap to $3.88$ points (Table~\ref{tab:ci}). The $1.38$-point gap in Table~\ref{tab:primary} also reflects changes to the information boundary, billing, tuning and endpoint. Their individual contributions cannot be recovered by subtracting these means.
\paragraph{Uncertainty across seeds.}
Table~\ref{tab:ci} reports five-seed estimates. On AppWorld, the $95\%$ intervals for DECAF ($77.3\pm1.6$) and TAPE ($68.3\pm1.5$) are well separated. On Sokoban the accuracy intervals overlap, and on MCP-Universe the means coincide. On the latter, DECAF's benefit is lower cost at the same mean accuracy ($464.9$ versus $661.5$ cents).

\subsection{What can a planner do with a visible cap?}
\label{subsec:budget-sweep}
An external cutoff terminates a run when it exhausts its budget. A controller that sees the balance can change what it does before reaching that point. We compare these interventions under the original in-task prices. The base cap is benchmark-specific and calibrated on successful uncapped development runs (Appendix~\ref{app:hyperparams}).

\begin{table}[!htbp]
\centering\small
\caption{\textbf{Two ways to impose the base cap.} Accuracy (\%). External stopping truncates TAPE. The two internal columns expose the budget to both policies. The last column compares only those two columns.}
\label{tab:interfaces}
\begin{tabular}{lrrrr}
\toprule
& External & \multicolumn{2}{c}{Internal} & Internal gap\\
\cmidrule(lr){3-4}
Benchmark & TAPE & TAPE & DECAF & (pp)\\
\midrule
ALFWorld &85.9&91.3&94.8&3.5\\
Sokoban &49.4&57.0&64.0&7.0\\
MuSiQue &48.6&52.9&58.3&5.4\\
MCP-Universe &53.1&58.1&60.2&2.1\\
AppWorld &64.0&69.8&78.6&8.8\\
\bottomrule
\end{tabular}
\end{table}

On Sokoban, TAPE solves $49.4\%$ under external stopping and $57.0\%$ when it can use the balance. DECAF reaches $64.0\%$ with the balance visible. Subtracting $49.4$ from $64.0$ would conflate a change of policy with a change of interface. Across the five internal comparisons the gap averages $5.36$ points. A budget can steer a planner away from a high-scoring but unreliable route. Uncapped accuracy therefore need not bound the accuracy of a different, budget-conditioned policy.

\paragraph{Can an earlier answer explain the gap?}
Allowing a best-effort answer at the cap brings the four planners' no-answer rates within two points on AppWorld (Table~\ref{tab:forced-commit}). In this separate rerun, TAPE's accuracy rises from $63.5\%$ to $64.8\%$, leaving a $12.3$-point gap to DECAF. A timely response can still reflect an incomplete plan.
This rerun has its own control (Appendix~\ref{app:stopping}).

\section{Which decisions are worth paying for?}
\subsection{Does the gate identify useful repairs?}
\label{sec:audit}
\begin{figure}[!t]
\centering
\includegraphics[width=\textwidth]{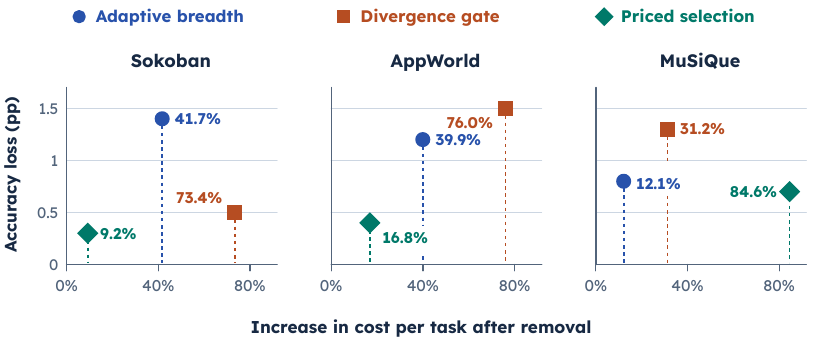}
\caption{\textbf{Removing one decision at a time.} Each marker compares an ablated planner with full DECAF. Moving right indicates higher cost, and moving up indicates a larger accuracy loss in percentage points. Labels give the relative cost increase (Table~\ref{tab:ablation}).}
\label{fig:ablation}
\end{figure}

On AppWorld, removing the gate (Figure~\ref{fig:ablation}) raises token expenditure from $146.7$ to $258.2$ cents and lowers accuracy from $77.3\%$ to $75.8\%$ (Table~\ref{tab:ablation}). The two agents encounter different states. To compare their options at the same decision point, we replay 100 AppWorld mismatches, 50 from each gate decision. We exclude hard failures and require both a valid affordable incumbent and enough budget to replan.

We clone each state with the same remaining balance. One branch buys a plan, the other executes the incumbent's next action once. Both then resume DECAF. We run four paired continuations per state and charge all subsequent actions and computation. With success $R\in\{0,1\}$ and post-snapshot expenditure $C$, define $U=R-C/\overline c_{1\times}$. We group by the original decision before measuring the difference.
\begin{table}[!htbp]
\centering\small
\caption{\textbf{Replan minus continue on the same state.} Positive utility favors replanning. Each row averages over one decision group. The controller never observes these counterfactuals.}
\label{tab:audit}
\begin{tabular}{lrrr}
\toprule
Original decision & $\Delta$success (pp) & $\Delta C/\overline c_{1\times}$ & $\Delta U$\\
\midrule
Request repair & $+12.0$ & $+0.050$ & $+0.070$\\
Continue & $+1.0$ & $+0.040$ & $-0.030$\\
\bottomrule
\end{tabular}
\end{table}

The two groups pay similar premiums to replan (Table~\ref{tab:audit}). The difference comes from success. For requested repairs the gain of $0.12$ exceeds the normalized cost of $0.05$. For continuation states a gain of $0.01$ falls short of $0.04$. This supports the gate as a screening rule on replayable states. The balanced sample cannot tell us how frequently repairs pay off in deployment.

\paragraph{How much must success be worth?}
To check whether the audit depends on one exchange rate, let $w$ multiply normalized spending in $U$. From the rounded group means in Table~\ref{tab:audit}, the two utility differences are
\[
 \Delta U_{\rm request}(w)=0.12-0.050w,\qquad
 \Delta U_{\rm continue}(w)=0.01-0.040w.
\]
For $0.25<w<2.4$, the two groups favor different actions on average. At lower prices even the small success gain in continuation states can justify replanning. Above the upper threshold neither group benefits on average. These break-even prices describe the recorded continuations. Changing the controller's own penalty would change which states it visits.

\subsection{What does a cheaper path give up?}
\begin{table}[!htbp]
\centering\small
\caption{\textbf{Fixed-graph comparison.} Each pair uses the same candidates. Accuracy (\%) and token cost (cents/task) under highest-score and cost-regularized selection. Savings are relative to highest-score selection.}
\label{tab:fixed}
\begin{tabular}{lrrrrr}
\toprule
&\multicolumn{2}{c}{Highest score}&\multicolumn{2}{c}{Priced selection}&\\
\cmidrule(lr){2-3}\cmidrule(lr){4-5}
Benchmark & Acc. & Cost & Acc. & Cost & Saved\\
\midrule
MuSiQue &57.9&252.8&56.3&150.1&40.6\%\\
AppWorld &77.2&243.0&77.6&143.8&40.8\%\\
MCP-Universe &58.5&630.7&57.0&483.5&23.3\%\\
\bottomrule
\end{tabular}
\end{table}

On MuSiQue, pricing sacrifices $1.6$ points for a $40.6\%$ saving when the graph stays fixed (Table~\ref{tab:fixed}). In a full rerun the agent can instead visit different states and construct new graphs. Removing the price penalty then raises cost from $145.7$ to $268.9$ cents and lowers accuracy from $56.7\%$ to $56.0\%$. The direction of the accuracy change reverses. Likewise, the AppWorld highest-score cost of $243.0$ cents is conditional on fixed candidates, whereas $171.4$ cents comes from a complete rerun. Both experiments charge replanning consistently.

\paragraph{Equal prices still penalize extra moves.}
If a move costs $c_0$, two feasible paths with lengths $k$ and $k+2$ incur a penalty difference of $2\lambda_{\$}c_0$. The penalty cancels only for equal total cost. On Sokoban, removing it raises mean token expenditure from $51.1$ to $55.8$ cents even though every move costs the same. The aggregate is consistent with a change in route choice but cannot tell us how many extra moves occurred.
\subsection{Drafting and recovery}
TAPE and DECAF share a plan graph representation, so we can compare draft quality and recovery (Table~\ref{tab:planning_eff}). On AppWorld, DECAF drafts $2.3$ plans per task on average, compared with $7.0$ for TAPE across the task. A larger share of DECAF's drafts are executable to the goal ($78.8\%$ versus $42.5\%$). The count includes all drafts in a task, whereas breadth controls a single construction.

On Sokoban, DECAF recovers from $63.6\%$ of its repair attempts at $4.4$ cents per recovery. TAPE recovers from $36.0\%$ at $50.1$ cents. These rates describe attempts selected by different policies. To test the contribution of the gate directly, we remove it from DECAF. Cost rises from $51.1$ to $88.6$ cents per task, while accuracy falls from $57.5\%$ to $57.0\%$.

\paragraph{Beyond the original graph.}
Giving BATS and BAVT adaptive breadth improves AppWorld accuracy by $5.3$ and $5.6$ points. The cost changes have opposite signs. BATS spends $11.7$ cents more and BAVT $9.2$ cents less per task (Table~\ref{tab:breadth-iso}). Adaptive breadth can improve success without saving money.
\begin{table}[!htbp]
\centering
\begin{tabular}{l cc cc}
\toprule
& \multicolumn{2}{c}{AppWorld} & \multicolumn{2}{c}{MuSiQue} \\
\cmidrule(lr){2-3}\cmidrule(lr){4-5}
Method & Acc & Cost & Acc & Cost \\
\midrule
BATS (uniform cap)          & 64.5 & 140.3 & 51.2 & 158.6 \\
BATS $+$ escalation breadth & 69.8 & 152.0 & 53.9 & 150.0 \\
BAVT (uniform cap)          & 64.7 & 187.2 & 52.2 & 165.9 \\
BAVT $+$ escalation breadth & 70.3 & 178.0 & 54.5 & 158.0 \\
DECAF, uniform breadth      & 73.1 & 171.0 & 54.8 & 162.0 \\
DECAF (full)                & 77.3 & 146.7 & 56.7 & 145.7 \\
\bottomrule
\end{tabular}
\caption{\textbf{Transferring adaptive breadth.} Five seeds. Accuracy (\%) and cost (cents/task).}
\label{tab:breadth-iso}
\end{table}

On MuSiQue, escalation improves BATS and BAVT by $2.7$ and $2.3$ points while saving $8.6$ and $7.9$ cents, respectively. In the reverse intervention, uniform breadth raises DECAF's cost by $24.3$ cents on AppWorld and $16.3$ on MuSiQue and lowers accuracy by $4.2$ and $1.9$ points.

\begin{figure}[!t]
\centering
\includegraphics[width=\textwidth]{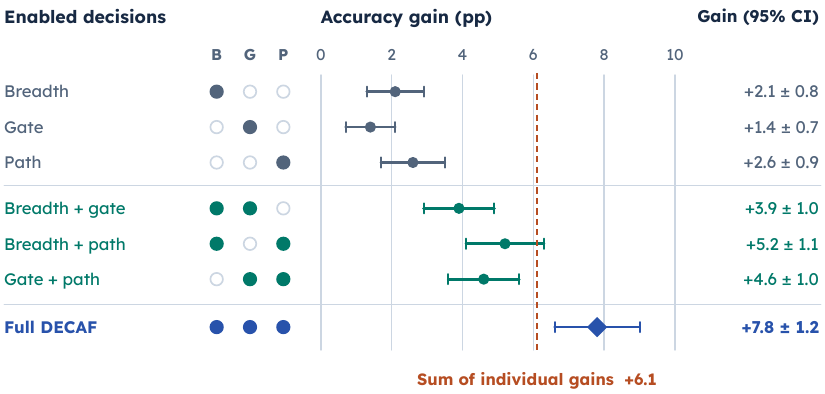}
\caption{\textbf{Combining the three decisions at the base cap.} Filled circles indicate enabled decisions (breadth, gate and path). Points show mean gains over the all-disabled planner across AppWorld, MuSiQue and MCP-Universe. Whiskers give $95\%$ intervals over five shared seeds. The dashed line sums the three individual gains (Table~\ref{tab:interaction}).}
\label{fig:interaction}
\end{figure}
\subsection{Do the decisions interact?}
At the base cap, the three individual gains sum to $6.1$ points over the all-disabled planner. Enabling all three yields $7.8$ points. The paired difference is $1.7$ points ($95\%$ CI $[0.7,2.7]$) across five shared seeds (Table~\ref{tab:interaction}).

\paragraph{Which combinations account for the difference?}
Breadth and gating together gain $3.9$ points, exceeding the sum of their individual gains by $3.9-(2.1+1.4)=0.4$ points (Figure~\ref{fig:interaction}). Pairing priced selection with breadth or gating adds $0.5$ or $0.6$ points beyond the corresponding sums. These pairwise terms account for $1.5$ of the $1.7$ points, leaving $0.2$ for the three-way term. The interval applies to the total interaction. The reference for all gains is the all-disabled policy, which differs from TAPE.

\section{Limitations and conclusion}
DECAF can stop at an optimistic simulation, merge states that differ in an important detail or reserve too little for an expensive tool. On a fixed graph the cheaper route sometimes loses accuracy. The strongest evidence for the policy is that it lowers spending in all five fully charged comparisons. The smaller success gains warrant caution, particularly without paired intervals for that protocol. The replay audit suggests a practical rule. Even an affordable repair can be wasteful. Among the states selected for continuation, paying for a new plan buys only one additional success per hundred continuations on average.

Replanning can extend an episode beyond one graph's depth limit. We have not evaluated DeepPlanning \citep{zhang2026deepplanning}. A travel budget constrains an itinerary, whereas our budget pays for the computation that produces it. Latency and irreversible mistakes remain open concerns.

\subsection*{AI use statement}
We used generative AI to assist with writing and editing the manuscript, coding, clarifying the path constraints, preparing figures from tabulated results, interpreting comparisons and checking numerical consistency. We did not use generative AI assistants to conduct the experiments. The language models used as agents, simulators and judges are part of the experimental protocol described in Sections~\ref{sec:method} and~\ref{sec:experiments}. The authors take responsibility for the paper, code and figures.

\subsection*{Ethics statement}
The experiments use public benchmarks and involve no human subjects or collection of personal data. The payment example illustrates planning in a simulated setting. A spending cap cannot authorize a transaction or verify its recipient. Deployments that permit irreversible actions require independent permission checks and safeguards. The first author carried out this work during an internship at Amazon.

\subsection*{Reproducibility statement}
We give the decision rules in Section~\ref{sec:method} and the experimental controls in Section~\ref{sec:experiments}. Appendix~\ref{app:hyperparams} identifies calibration quantities and reporting limits. Tables~\ref{tab:main}, \ref{tab:ablation}, \ref{tab:interaction} and~\ref{tab:exhaustion} provide the values for the corresponding plots. The five-seed intervals in Table~\ref{tab:ci} do not apply to Table~\ref{tab:primary}.

\bibliography{iclr2027_conference}
\bibliographystyle{assets/plainnat}

\clearpage

\beginappendix
\section{Implementation details}
\subsection{Benchmark Details}
\label{app:benchmarks}
We evaluate on five benchmarks chosen to span the demands a planner must handle: synthetic and real tools, reversible and irreversible dynamics, and uniform and highly heterogeneous action costs.

\textbf{AppWorld} \citep{trivedi2024appworld} runs multi-step tasks across simulated apps and APIs, where a single wrong plan can waste many downstream calls, stressing long-horizon tool use. \textbf{ALFWorld} \citep{shridhar2021alfworld} is
a text-embodied household environment with long, partially observable action sequences. \textbf{Sokoban} \citep{weber2017sokoban} is a grid puzzle whose irreversible dead-ends punish shallow planning, so a mistaken push cannot be undone.
\textbf{MuSiQue} \citep{trivedi2022musique} is multi-hop question answering in which each hop is a priced retrieval step, and the retrievers span a wide cost range, which is what makes its path selection non-trivial. \textbf{MCP-Universe} \citep{luo2025mcpuniverse} runs live tool use over
real Model Context Protocol servers; we use its financial-analysis domain over yfinance, which needs no external API keys.

\subsection{Baseline Details}
\label{app:baselines}
For the original protocol we use the following settings. \textbf{ReAct} \citep{yao2023react} interleaves one reasoning step and one action per turn with no plan graph. \textbf{Plan-and-Act}
\citep{erdogan2025planandact} commits to a single upfront plan and executes it without re-planning. We configure \textbf{TAPE} \citep{jeong2026tape} with fixed breadth and replanning after every execution mismatch. \textbf{RAP} \citep{hao2023rap} and \textbf{CATS} \citep{zhang2025cats} use Monte Carlo tree search with 16 rollouts per decision. TAPE uses $M=5$ per construction. \textbf{BATS} \citep{liu2025bats} and \textbf{BAVT} \citep{li2026bavt} condition on the remaining task budget. These settings describe the original comparisons. Table~\ref{tab:primary} instead uses matched development tuning.

\subsection{Cost Model and Metrics}
\label{app:cost-table}
\begin{table}[!htbp]
\centering\small
\begin{tabular}{lrr}
\toprule
Model & Input (\$/1M) & Output (\$/1M) \\
\midrule
Haiku 4.5 & 1.00 & 5.00 \\
Opus 4.5 & 5.00 & 25.00 \\
Fable 5 & 10.00 & 50.00 \\
\bottomrule
\end{tabular}
\caption{Token pricing for the listed models: USD per one million tokens for each model. The token-cost of a run is its measured input and output tokens multiplied by these rates.}
\label{tab:token_price}
\end{table}

\begin{table}[!htbp]
\centering\small
\begin{tabular}{lllc}
\toprule
Benchmark & Cost regime & Priced action type & Unit cost (\textcent) \\
\midrule
\multirow{3}{*}{AppWorld} & \multirow{3}{*}{heterogeneous} & app read / query (list, get) & 0.5 \\
& & app write / action (send, post, pay) & 1.0 \\
& & cross-app search / document parse & 3.0 \\
\midrule
ALFWorld & uniform & environment action & 1.0 \\
\midrule
Sokoban & uniform & grid move / push & 1.0 \\
\midrule
\multirow{3}{*}{MuSiQue} & \multirow{3}{*}{heterogeneous} & BM25 sparse retrieval & 0.5 \\
& & dense retrieval & 2.0 \\
& & dense retrieval + LLM read/rerank & 6.0 \\
\midrule
\multirow{3}{*}{MCP-Universe} & \multirow{3}{*}{heterogeneous} & single-endpoint quote lookup & 0.5 \\
& & historical / multi-point data pull & 1.5 \\
& & multi-endpoint aggregation + synthesis & 4.0 \\
\bottomrule
\end{tabular}
\caption{\textbf{Per-benchmark in-task action costs.} Each priced action type carries a unit cost in cents.}
\label{tab:action_cost}
\end{table}

\paragraph{Two ledgers.}
In the original experiments the cap applies to the in-task ledger. A planning-only call consumes its token charge, including any simulation that issues no real action. Actions use the benchmark tariffs in Table~\ref{tab:action_cost}, with assigned prices where a benchmark lacks them. We report input and output token expenditure separately and never add the reported token total to the capped ledger. The historical aggregates do not resolve the inference component within individual action debits. The fully charged studies meter realized inference and actual tool fees, counting each online call once. A forecast reserves capacity without debiting it again on execution.

\paragraph{Metrics.}
We measure task-goal completion on AppWorld, success on ALFWorld and MCP-Universe, puzzles solved on Sokoban and answer accuracy on MuSiQue. We count a task as exhausted when it reaches the limit without an answer. A submitted but incorrect answer is an accuracy failure and does not count toward this exhaustion rate.

\subsection{Priced-Path ILP: Variables and Flow Constraints}
\label{app:ilp}
This appendix expands the Stage~2 integer program. Let $G=(V,E)$ be the plan-graph DAG produced by Stage~1, with a single start node $v_0$ and a set of goal nodes $G^\star\subseteq V$. Depth $\ell\in\{1,\dots,L\}$ indexes position along the
executed path, with $L$ an upper bound on path length in nodes. We use two binary families: $y_{v,\ell}\in\{0,1\}$ indicates node $v$ is visited at depth $\ell$, and $x_{e,\ell}\in\{0,1\}$ indicates edge $e=(u{\to}v)$ is
traversed from depth $\ell$ to $\ell+1$. Node score $s(v)$ is the three-way $\{-1,0,+1\}$ tag emitted by the Stage~1 simulator, rescaled to $[0,1]$; $c(a_v)$ is the priced cost of the action attached to $v$.

We pin a dummy source with zero cost and score. Depth one denotes the source, so the first action has exponent zero. The program is
\[
\max_{x,y}\ \sum_{\ell}\sum_{v} \big(\gamma^{\max(0,\ell-2)}\, s(v) - \lambda_{\$}\, c(a_v)\big)\, y_{v,\ell}
\]
subject to
\begin{align}
y_{v_0,1} &= 1, & &\text{(start pinned)}\\
\sum_{g\in G^\star}\sum_{\ell=1}^{L} y_{g,\ell} &= 1, & &\text{(exactly one goal)}\\
\sum_{v\in V} y_{v,\ell} &\le 1 && \forall\,\ell, & &\text{(one node per depth)}\\
y_{v,\ell} \;-\; \sum_{e:\,\mathrm{tgt}(e)=v} x_{e,\ell-1} &= 0 && \forall\, v\ne v_0,\ \ell\ge 2, & &\text{(incoming flow)}\\
\sum_{e:\,\mathrm{src}(e)=v} x_{e,\ell} \;-\; y_{v,\ell} &= 0 && \forall\, v\notin G^\star,\ \ell<L, & &\text{(outgoing flow)}\\
\sum_{\ell,v} c(a_v)\, y_{v,\ell} &\le b. & & & &\text{(budget)}
\end{align}
We treat goals as terminal, with no outgoing edges, and the start as a source, with no incoming edges. For a complete path formulation, impose $y_{v_0,\ell}=0$ for $\ell>1$ and $y_{v,L}=0$ for non-goals. These boundary conditions prevent a disconnected restart or an unfinished path at the last depth. We use CBC branch-and-bound for graphs of up to about $100$ nodes and $L\le12$.
\subsection{Hyperparameters and Cost Settings}
\label{app:hyperparams}
Unless varied explicitly, the cost penalty $\lambda_{\$}$ equals the reciprocal of the base cost. The same coefficient prices actions in Stage~2 and repairs in Stage~3.
\begin{center}
\small
\begin{tabular}{llll}
\toprule
Symbol & Value & Where used & Role\\
\midrule
$\gamma$ & $0.5$ & Stage~2 objective & depth discount on node score\\
$M_{\max}$ & $8$ & Stage~1 & cap on plan-graph breadth\\
$\lambda_{\$}$ & $1/\overline{c}_{1\times}$ per bench. & Stages 2, 3 & normalizes value against cost\\
$\delta_{\min}$ & $0.15$ & Stage~3 gate & suppresses harmless drift\\
$\mathrm{slack}$ & $0.05$ & Stage~3 gate & hysteresis on borderline mismatches\\
$c_{\text{replan}}$ & measured per bench. & Stage~3 gate & priced cost of one Stage~1 build\\
\bottomrule
\end{tabular}
\end{center}
The reference $\overline c_{1\times}$ averages successful uncapped development runs for each benchmark. The original runs used Claude Fable~5. We estimate $c_{\rm replan}$ as mean Stage~1 construction cost on the development split. The available records do not specify absolute caps, the precise reference planner configuration, calibration counts or per-benchmark rebuild charges. We report relative budget levels only. The fallback and response reserves are specified symbolically because their numerical settings are unavailable. The fully charged comparison uses matched actual-cost limits. Its summary does not identify an exact cap multiplier, so we do not assign it to a point on the original sweep.

\paragraph{Original progress signals.} $q(\cdot)\in[0,1]$ is rescaled from the closest native goal-progress measurement each benchmark exposes. Sokoban: fraction of boxes on target. ALFWorld: fraction of declared subgoals
completed. AppWorld and MuSiQue: fraction of task-required entities and sub-actions completed, as scored by the LLM judge described in Appendix~\ref{app:judge}. MCP-Universe: the benchmark's own graded success signal. Where a benchmark exposes no native progress measure, the Stage~1 three-way node score $\{-1,0,+1\}$ is mapped to $\{0,0.5,1\}$ and used in its place.

\subsection{LLM-Judge Protocol}
\label{app:judge}
In the original protocol three benchmarks have open-ended answers that string matching scores unreliably: AppWorld, MuSiQue, and MCP-Universe. On these DECAF and every baseline are scored by the same two-stage rubric, so no arm is judged more leniently than another.

\paragraph{Exact match first.} Each response is first scored by the benchmark's native checker: normalized exact match for MuSiQue, the task-goal state check for AppWorld, and the graded success signal for MCP-Universe. The judge is invoked
only when this native check is ambiguous, meaning a non-empty answer that neither exactly matches nor cleanly fails. This keeps judge invocation to the minority of cases: it fires on $18.4\%$ of AppWorld, $22.1\%$ of MuSiQue, and $15.7\%$ of
MCP-Universe responses, so most scores never touch the judge.

\paragraph{Judge inputs.}
Claude Opus~4.5 receives the task, reference answer or goal specification, and final response. It returns a binary verdict and a one-line justification. We omit planner identity and spending from the input and use the same prompt and invocation rule across methods.

\section{Protocol details and additional controls}
\subsection{Uncapped runs and uncertainty}
Tables~\ref{tab:main} and~\ref{tab:ci} use the original progress signals and token accounting. These intervals apply only to that experiment. Figure~\ref{fig:frontier} plots the same operating points.
\begin{table*}[t]
\centering
\resizebox{0.98\textwidth}{!}{%
\begin{tabular}{l ccccc}
\toprule
Method & ALFWorld & Sokoban & MuSiQue & MCP-Universe & AppWorld \\
\midrule 
\multicolumn{6}{c}{\emph{Accuracy} ($\uparrow$)} \\
\midrule
ReAct          & 61.7 & 7.8  & 38.2 & 52.5 & 58.8 \\
Plan-and-Act   & 84.5 & 15.6 & 44.3 & 55.0 & 62.3 \\
CATS           & 84.1 & 55.2 & 47.7 & 45.1 & 61.4 \\
BATS           & 65.3 & 28.8 & 51.2 & 54.4 & 64.5 \\
BAVT           & 66.4 & 45.3 & 52.2 & 56.6 & 64.7 \\
RAP            & 80.4 & 45.5 & 48.8 & 40.5 & 57.9 \\
TAPE           & 89.1 & 54.7 & 51.3 & \textbf{57.5} & 68.3 \\
\textbf{DECAF} & \textbf{92.7} & \textbf{57.5} & \textbf{56.7} & \textbf{57.5} & \textbf{77.3} \\
\midrule
\multicolumn{6}{c}{\emph{Cost} (cents per task, $\downarrow$)} \\
\midrule
ReAct          & \textbf{6.8}  & \textbf{3.4}  & \textbf{40.3}  & 638.1 & \textbf{100.3} \\
Plan-and-Act   & 46.7 & 12.2 & 191.5 & 566.1 & 120.2 \\
CATS           & 75.3 & 105.3 & 257.9  & 668.3 & 274.7 \\
BATS           & 15.8 & 18.7 & 158.6 & 588.7 & 140.3 \\
BAVT           & 17.3 & 17.2 & 165.9 & 597.3 & 187.2 \\
RAP            & 110.7 & 122.7 & 310.4  & 654.7 & 288.2 \\
TAPE           & 53.7 & 75.4 & 270.3 & 661.5 & 259.4 \\ 
\textbf{DECAF} & 45.9 & 51.1 & 145.7 & \textbf{464.9} & 146.7 \\
\bottomrule
\end{tabular}
}
\caption{\textbf{Uncapped performance.} Bold marks the highest accuracy and the lowest token cost in cents per task across all methods in each column.}
\label{tab:main}
\end{table*}
\begin{table}[!htbp]
\centering\small
\begin{tabular}{llcccc}
\toprule
Benchmark & Baseline & Base acc. & DECAF acc & Base cost & DECAF cost \\
\midrule
ALFWorld     & TAPE & $89.1\pm1.4$ & ${92.7\pm1.2}$ & $53.7\pm2.1$  & ${45.9\pm1.8}$ \\
Sokoban      & CATS & $55.2\pm1.8$ & $57.5\pm1.5$          & $105.3\pm4.0$ & ${51.1\pm2.2}$ \\
MuSiQue      & BAVT & $52.2\pm1.5$ & ${56.7\pm1.3}$ & $165.9\pm5.1$ & ${145.7\pm4.4}$ \\
MCP-Universe & TAPE & $57.5\pm1.5$ & $57.5\pm1.4$          & $661.5\pm9.0$ & ${464.9\pm7.0}$ \\
AppWorld     & TAPE & $68.3\pm1.5$ & ${77.3\pm1.6}$ & $259.4\pm6.2$ & ${146.7\pm4.5}$ \\
\bottomrule
\end{tabular}
\caption{\textbf{Variation across seeds.} Each baseline has the highest baseline accuracy on its benchmark. Means and $95\%$ confidence intervals over five seeds. Accuracy is in percent and cost in cents per task.}
\label{tab:ci}
\end{table}
The choice of baseline matters. ReAct costs least on four benchmarks. On Sokoban it spends just $3.4$ cents per task but solves only $7.8\%$ of puzzles. CATS solves $55.2\%$, the best baseline result there, at $105.3$ cents. DECAF solves $57.5\%$ at $51.1$ cents. Across benchmarks, choosing the most accurate baseline separately for each task suite reduces DECAF's mean lead to $3.9$ points.

\paragraph{Which operating points remain competitive?}
Figure~\ref{fig:frontier} distinguishes two reasons to choose a planner. On ALFWorld, BAVT costs $17.3$ cents and achieves $66.4\%$ accuracy. Increasing the spend to $45.9$ cents with DECAF buys another $26.3$ points. On MCP-Universe the choice is simpler. DECAF ties the best accuracy and costs less than every alternative, including ReAct. The frontier also clarifies why the aggregate cost ratio alone cannot guide deployment on a single task suite.

\subsection{External stopping and forced responses}
\label{app:stopping}
The external control truncates TAPE without changing the choices leading to the cutoff. The DECAF reference in Table~\ref{tab:cap-baseline} repeats the operating point in Table~\ref{tab:main}. We do not use that column as the internal-budget sweep. For example, on AppWorld the reference is $77.3\%$ and the internal run reaches $78.6\%$.
\begin{table}[!htbp]
\centering
\begin{tabular}{l cc cc cc}
\toprule
& \multicolumn{2}{c}{TAPE (uncapped)} & \multicolumn{2}{c}{TAPE $+$ external cap} & \multicolumn{2}{c}{DECAF} \\
\cmidrule(lr){2-3}\cmidrule(lr){4-5}\cmidrule(lr){6-7}
Benchmark & Acc & Cost & Acc & Cost & Acc & Cost \\
\midrule
ALFWorld     & 89.1 & 53.7  & 85.9 & 49.8  & 92.7 & 45.9 \\
Sokoban      & 54.7 & 75.4  & 49.4 & 55.6  & 57.5 & 51.1 \\
MuSiQue      & 51.3 & 270.3 & 48.6 & 158.2 & 56.7 & 145.7 \\
MCP-Universe & 57.5 & 661.5 & 53.1 & 505.0 & 57.5 & 464.9 \\
AppWorld     & 68.3 & 259.4 & 64.0 & 161.0 & 77.3 & 146.7 \\
\bottomrule
\end{tabular}
\caption{\textbf{External stopping control.} Accuracy (\%) and token cost (cents/task). Only the middle pair applies an external cutoff to TAPE. See Table~\ref{tab:interfaces} for the comparison where both controllers use the budget.}
\label{tab:cap-baseline}
\end{table}
\begin{table}[!htbp]
\centering\small
\begin{tabular}{lcccc}
\toprule
& \multicolumn{2}{c}{No answer (\%) $\downarrow$} & \multicolumn{2}{c}{Capped accuracy (\%) $\uparrow$} \\
\cmidrule(lr){2-3}\cmidrule(lr){4-5}
Method & default & $+$commit & default & $+$commit \\
\midrule
CATS           & 26 & 2 & 54.0 & 56.5 \\
TAPE           & 12 & 1 & 63.5 & 64.8 \\
BATS           & 7  & 1 & 62.0 & 63.0 \\
\textbf{DECAF} & \textbf{2} & \textbf{0} & \textbf{76.9} & \textbf{77.1} \\
\bottomrule
\end{tabular}
\caption{\textbf{Forced answers on AppWorld.} In a separate $1\times$ rerun, each planner can submit its best available answer at the cap. Percentages include all tasks.}
\label{tab:forced-commit}
\end{table}
\begin{figure}[!t]
\centering
\includegraphics[width=\textwidth]{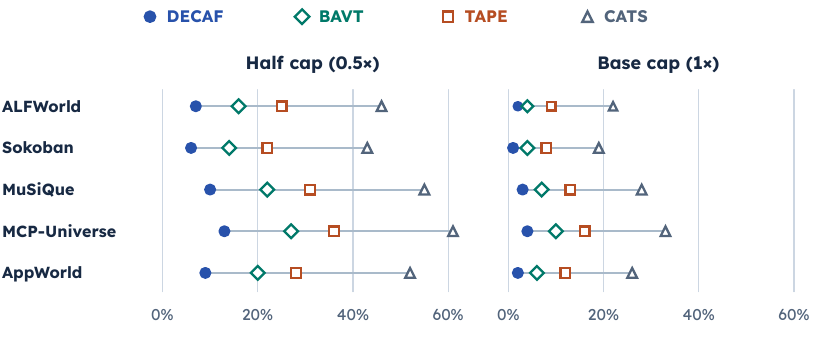}
\caption{\textbf{Running out of budget without an answer.} Each panel shows the percentage of all tasks that end at the spending limit without a response. Lower is better. We show the same four planners on a common scale at both caps. Table~\ref{tab:exhaustion} reports all eight.}
\label{fig:matched}
\end{figure}
\paragraph{How often does the agent run out of budget?}
We count a run as exhausted if it reaches the limit without returning an answer. At the base cap this occurs in $1$--$4\%$ of DECAF runs and $8$--$16\%$ of TAPE runs. Halving the cap raises these ranges to $6$--$13\%$ and $22$--$36\%$, respectively (Table~\ref{tab:exhaustion}). At the other extreme, tripling the cap increases DECAF's actual mean spend to $1.3$--$1.5$ times its base spend, compared with $2.7$--$2.9$ for CATS and RAP (Table~\ref{tab:spend_multiple}).

\paragraph{Where does the tighter cap hurt most?}
Halving the MCP-Universe cap raises TAPE's exhaustion rate from $16\%$ to $36\%$ and DECAF's from $4\%$ to $13\%$ (Figure~\ref{fig:matched}). The gap grows from $12$ to $23$ points. BAVT has the lowest half-cap exhaustion rate among the seven baselines on every benchmark, yet still ends without an answer on $14$--$27\%$ of tasks.

\subsection{Isolating execution reserves}
With the cap, final-response rule, adaptive breadth, gate and path objective held fixed, disabling only the Stage~1 check increases spending and budget-limited failures (Table~\ref{tab:reserve}). At half budget, reserving funds cuts failures from $20\%$ to $10\%$ while success rises by five points. The available aggregate does not identify the task split, so we treat this as a standalone diagnostic and exclude it from all benchmark means.
\begin{table}[!htbp]
\centering\small
\caption{\textbf{Reservation ablation.} Spend is normalized by the cap. Budget-limited failure and termination without a response are distinct measures.}
\label{tab:reserve}
\begin{tabular}{llrrr}
\toprule
Cap & Reserve & Success (\%) & Spend/cap & Budget-limited failure (\%)\\
\midrule
$0.5\times$ & Off &65.0&0.97&20.0\\
& On &70.0&0.84&10.0\\
$1\times$ & Off &75.0&0.86&7.5\\
& On &77.5&0.74&2.5\\
\bottomrule
\end{tabular}
\end{table}
\subsection{Dependence on the progress signal}
Charging for the judge's progress estimates raises cost from $146.7$ to $151.2$ cents on AppWorld and from $145.7$ to $149.6$ on MuSiQue. Replacing the judge with the three-level node score lowers accuracy by $1.3$ and $1.4$ points, respectively (Table~\ref{tab:progress-ablation}). These interventions answer different questions. Including the judge's calls in the ledger increases the cost estimate by $3.1\%$ and $2.7\%$ without changing accuracy. Removing the judge changes the information available to the repair gate, even though the cost remains within $1.2$ cents of the default on both benchmarks.

\subsection{How sensitive are the results to the model and prices?}
\label{subsec:tiers}
We repeat the TAPE comparison with four additional models on Sokoban, AppWorld and MuSiQue. DECAF has higher accuracy and lower cost in each of the twelve comparisons (Table~\ref{tab:tiers}).
\begin{table}[!htbp]\centering\small
\begin{tabular}{ll cc cc cc}
\toprule
& & \multicolumn{2}{c}{Sokoban} & \multicolumn{2}{c}{AppWorld} & \multicolumn{2}{c}{MuSiQue}\\
\cmidrule(lr){3-4}\cmidrule(lr){5-6}\cmidrule(lr){7-8}
Model & Method & Acc & Cost & Acc & Cost & Acc & Cost\\
\midrule
Haiku 4.5 & TAPE  & 41.2 & 24.1 & 51.7 & 88.3 & 43.6 & 121.4\\
          & DECAF & \textbf{44.8} & \textbf{16.9} & \textbf{59.4} & \textbf{52.1} & \textbf{48.9} & \textbf{66.2}\\
\midrule
Opus 4.5  & TAPE  & 60.3 & 142.7 & 74.1 & 486.2 & 55.8 & 503.1\\
          & DECAF & \textbf{63.1} & \textbf{97.4} & \textbf{81.6} & \textbf{279.5} & \textbf{60.2} & \textbf{271.8}\\
\midrule
GPT-5     & TAPE  & 61.5 & 150.0 & 75.8 & 500.0 & 57.0 & 520.0\\
          & DECAF & \textbf{64.0} & \textbf{101.0} & \textbf{82.9} & \textbf{286.0} & \textbf{61.3} & \textbf{280.0}\\
\midrule
GLM-5.2   & TAPE  & 52.0 & 60.0 & 66.0 & 210.0 & 50.0 & 230.0\\
          & DECAF & \textbf{55.4} & \textbf{40.0} & \textbf{73.5} & \textbf{128.0} & \textbf{54.8} & \textbf{130.0}\\
\bottomrule
\end{tabular}
\caption{\textbf{Model transfer.} Accuracy (\%) and cost (cents/task) across four additional models.}
\label{tab:tiers}
\end{table}

All four models gain most on AppWorld ($7.1$--$7.7$ points), compared with $2.5$--$3.6$ points on Sokoban. Comparing costs within each model holds its token prices fixed.

\paragraph{Limits of the cross-model records.}
Opus has half the input and output unit prices of Fable in Table~\ref{tab:token_price}. Yet AppWorld TAPE costs $486.2$ versus $259.4$ cents. With only those rates, the implied ratio of input tokens plus five times output tokens is $2(486.2/259.4)=3.75$. This arithmetic cannot recover the actual usage mix. No auxiliary model charges were included. We lack the original token breakdown, cache accounting, pre-rounding totals and complete historical rate cards for GPT-5 and GLM-5.2. We therefore retain the reported aggregates for within-model comparisons only and cannot explain their rounding or independently reconstruct the bills.
\paragraph{How much do the assigned prices matter?}
We vary the spread of action prices while keeping the model fixed. On MuSiQue, compressing the spread reduces the TAPE-to-DECAF cost ratio from $1.86$ to $1.70$. Expanding it raises the ratio to $2.02$ (Table~\ref{tab:price-sens}). Increasing the penalty $\lambda_{\$}$ changes the planner's preferences at fixed prices. Doubling it lowers DECAF's cost on MuSiQue from $145.7$ to $118.4$ cents while reducing accuracy from $56.7\%$ to $55.6\%$ (Table~\ref{tab:lambda-sens}).

\paragraph{Discounting future progress.}
On MuSiQue, raising $\gamma$ from $0.25$ to $1$ increases accuracy from $55.9\%$ to $57.0\%$ and cost from $140.0$ to $151.0$ cents (Table~\ref{tab:gamma-sens}). The tested price penalties produce a wider cost range of $118.4$--$175.3$ cents.
\section{Budget and mechanism diagnostics}
\subsection{Cap levels and realized spending}
An uncapped mean token bill does not determine the probability of exhausting a capped ledger. For example, ReAct averages $6.8$ cents on ALFWorld without a cap and exhausts the base budget without answering on $10\%$ of runs. Table~\ref{tab:exhaustion} reports how often runs end without an answer. Table~\ref{tab:spend_multiple} normalizes each planner's spending at the enlarged cap by its own base spend.
  \begin{table}[!htbp]
  \centering\small
  \begin{tabular}{lcccccccccc}
  \toprule
  & \multicolumn{2}{c}{ALFWorld} & \multicolumn{2}{c}{Sokoban} & \multicolumn{2}{c}{MuSiQue} & \multicolumn{2}{c}{MCP-U} & \multicolumn{2}{c}{AppWorld} \\
  \cmidrule(lr){2-3}\cmidrule(lr){4-5}\cmidrule(lr){6-7}\cmidrule(lr){8-9}\cmidrule(lr){10-11}
  Method & 0.5$\times$ & 1$\times$ & 0.5$\times$ & 1$\times$ & 0.5$\times$ & 1$\times$ & 0.5$\times$ & 1$\times$ & 0.5$\times$ & 1$\times$ \\
  \midrule
  ReAct         & 28 & 10 & 24 & 8  & 33 & 13 & 38 & 16 & 35 & 14 \\
  Plan-and-Act  & 24 & 8  & 21 & 7  & 29 & 11 & 34 & 14 & 30 & 11 \\
  CATS          & 46 & 22 & 43 & 19 & 55 & 28 & 61 & 33 & 52 & 26 \\
  RAP           & 43 & 19 & 40 & 17 & 51 & 25 & 58 & 30 & 48 & 23 \\
  BATS          & 18 & 5  & 16 & 4  & 24 & 8  & 29 & 11 & 22 & 7 \\
  BAVT          & 16 & 4  & 14 & 4  & 22 & 7  & 27 & 10 & 20 & 6 \\
  TAPE          & 25 & 9  & 22 & 8  & 31 & 13 & 36 & 16 & 28 & 12 \\
  \textbf{DECAF}& \textbf{7} & \textbf{2} & \textbf{6} & \textbf{1} & \textbf{10} & \textbf{3} & \textbf{13} & \textbf{4} & \textbf{9} & \textbf{2} \\
  \bottomrule
  \end{tabular}
\caption{\textbf{Exhaustion rate.} Percentage of tasks ending at the cap without an answer.}
  \label{tab:exhaustion}
  \end{table}
\begin{table}[!htbp]
\centering
\small
\begin{tabular}{lccccc}
\toprule
Method & ALFW. & Soko. & MuSiQue & MCP-U & AppW. \\
\midrule 
ReAct         & 1.7 & 1.7 & 1.7 & 1.8 & 1.8 \\
Plan-and-Act  & 1.8 & 1.8 & 1.8 & 1.9 & 1.9 \\
CATS          & 2.8 & 2.8 & 2.9 & 2.9 & 2.9 \\
BATS          & 1.1 & 1.1 & 1.2 & 1.3 & 1.3 \\
BAVT          & 1.2 & 1.2 & 1.4 & 1.4 & 1.5 \\
RAP           & 2.7 & 2.7 & 2.8 & 2.8 & 2.9 \\
TAPE          & 1.7 & 1.7 & 2.0 & 2.0 & 2.1 \\
\textbf{DECAF}& 1.3 & 1.3 & 1.4 & 1.4 & 1.5 \\
\bottomrule
\end{tabular}
\caption{Mean spend at $3\times$ divided by mean spend at $1\times$ for each method.}
\label{tab:spend_multiple}
\end{table}
\subsection{Planning and recovery}
Table~\ref{tab:planning_eff} measures draft quality on AppWorld and recovery on Sokoban. Table~\ref{tab:ablation} removes each decision separately.
\begin{table}[!htbp]
\centering
\small
\begin{tabular}{lcc}
\toprule
Metric (DECAF vs.\ TAPE) & DECAF & TAPE \\
\midrule
Mean candidate plans per task $\downarrow$        & \textbf{2.3} & 7.0 \\
Valid-plan ratio $\uparrow$                        & \textbf{78.8}\% & 42.5\% \\
\midrule
Re-plan recovery rate $\uparrow$                   & \textbf{63.6}\% & 36.0\% \\
Cost per recovery $\downarrow$                     & \textbf{4.4}\textcent & 50.1\textcent \\
\bottomrule
\end{tabular}
\caption{Drafting on AppWorld (first two rows) and recovery on Sokoban (last two).}
\label{tab:planning_eff}
\end{table}

\begin{table}[!htbp]
\centering
\small
\begin{tabular}{lccc}
\toprule
Configuration & Sokoban & AppWorld & MuSiQue \\
\midrule
Full DECAF               & \textbf{57.5} & \textbf{77.3} & \textbf{56.7} \\
$-$ adaptive breadth     & 56.1 & 76.1 & 55.9 \\
$-$ priced divergence gate             & 57.0 & 75.8 & 55.4 \\
$-$ priced path          & 57.2 & 76.9 & 56.0 \\
\midrule
\multicolumn{4}{l}{\emph{Cost (\textcent), same order}} \\
Full DECAF               & \textbf{51.1} & \textbf{146.7} & \textbf{145.7} \\
$-$ adaptive breadth     & 72.4 & 205.3 & 163.4 \\
$-$ priced divergence gate             & 88.6 & 258.2 & 191.2 \\
$-$ priced path          & 55.8 & 171.4 & 268.9 \\
\bottomrule
\end{tabular}
\caption{Removing one component at a time. Accuracy is in percent and cost in cents per task.}
\label{tab:ablation}
\end{table}
\section{Additional analyses}
\subsection{Cost-Table Sensitivity}
\label{app:cost-sensitivity}
We compress and expand the spread of action prices by $50\%$. The ratio of TAPE to DECAF cost ranges from $1.35$ to $2.02$ (Table~\ref{tab:price-sens}). Varying $\lambda_{\$}$ from half to twice its base value changes accuracy by at most $1.4$ points (Table~\ref{tab:lambda-sens}).
\begin{table}[!htbp]
\centering\small
\begin{tabular}{lcccccc}
\toprule
& \multicolumn{2}{c}{AppWorld} & \multicolumn{2}{c}{MuSiQue} & \multicolumn{2}{c}{MCP-Universe} \\
\cmidrule(lr){2-3}\cmidrule(lr){4-5}\cmidrule(lr){6-7}
Price spread & Acc & TAPE/DECAF & Acc & TAPE/DECAF & Acc & TAPE/DECAF \\
\midrule
Compress ($\times0.5$) & 77.0 & 1.61 & 56.5 & 1.70 & 57.4 & 1.35 \\
Base                   & 77.3 & 1.77 & 56.7 & 1.86 & 57.5 & 1.42 \\
Expand ($\times1.5$)   & 77.1 & 1.93 & 56.8 & 2.02 & 57.5 & 1.51 \\
\bottomrule
\end{tabular}
\caption{Accuracy (\%) of DECAF and the cost ratio of TAPE to DECAF as the spread of action prices varies.}
\label{tab:price-sens}
\end{table}

\begin{table}[!htbp]
\centering\small
\begin{tabular}{lcccccc}
\toprule
& \multicolumn{2}{c}{AppWorld} & \multicolumn{2}{c}{MuSiQue} & \multicolumn{2}{c}{MCP-Universe} \\
\cmidrule(lr){2-3}\cmidrule(lr){4-5}\cmidrule(lr){6-7}
$\lambda_{\$}$ & Acc & Cost & Acc & Cost & Acc & Cost \\
\midrule
$\times0.5$        & 77.6 & 172.0 & 57.0 & 175.3 & 57.6 & 520.4 \\
Base ($\times1$)   & 77.3 & 146.7 & 56.7 & 145.7 & 57.5 & 464.9 \\
$\times2$          & 76.4 & 121.2 & 55.6 & 118.4 & 56.9 & 409.7 \\
\bottomrule
\end{tabular}
\caption{Sensitivity to the price penalty. Accuracy (\%) and cost (cents/task).}
\label{tab:lambda-sens}
\end{table}

\subsection{Do the three axes interact?}
We use the same five seeds for every configuration. For each seed, we subtract the sum of the three individual improvements from the improvement of the full method over the same base. Pairwise terms sum to $1.5$ points, leaving $0.2$ points for the three-way term (Table~\ref{tab:interaction}).
\begin{table}[!htbp]
\centering
\small
\begin{tabular}{lc}
\toprule
Configuration & $\Delta$accuracy at $1\times$ budget \\
\midrule
base (no axes) & $0.0$ \\
\addlinespace
\multicolumn{2}{l}{\emph{Single axis}} \\
\quad adaptive breadth         & $+2.1 \pm 0.8$ \\
\quad priced divergence gate   & $+1.4 \pm 0.7$ \\
\quad priced path              & $+2.6 \pm 0.9$ \\
\quad \textit{sum of singles}  & \textit{$+6.1$} \\
\addlinespace
\multicolumn{2}{l}{\emph{Axis pair}} \\
\quad breadth $+$ gate         & $+3.9 \pm 1.0$ \\
\quad breadth $+$ priced path  & $+5.2 \pm 1.1$ \\
\quad gate $+$ priced path     & $+4.6 \pm 1.0$ \\
\addlinespace
\multicolumn{2}{l}{\emph{All three}} \\
\quad \textbf{DECAF (full)}    & $\mathbf{+7.8 \pm 1.2}$ \\
\midrule
interaction (full $-$ sum of singles) & $+1.7 \pm 1.0$ \\
\quad pairwise component       & $+1.5$ \\
\quad three-way component      & $+0.2$ \\
\bottomrule
\end{tabular}
\caption{Mean accuracy gains in points at $1\times$ on AppWorld, MuSiQue and MCP-Universe. The base uses fixed breadth, highest-score selection and replanning on every mismatch. Intervals are paired $95\%$ confidence intervals over five seeds.}
\label{tab:interaction}
\end{table}
\subsection{Progress estimates}
We replace the judge with node scores or charge its progress calls to the agent. Table~\ref{tab:progress-ablation} separates changes in the signal from changes in its accounting.
\begin{table}[!htbp]
\centering
\begin{tabular}{l cc cc}
\toprule
& \multicolumn{2}{c}{AppWorld} & \multicolumn{2}{c}{MuSiQue} \\
\cmidrule(lr){2-3}\cmidrule(lr){4-5}
DECAF variant & Acc & Cost & Acc & Cost \\
\midrule
default (judge progress, uncharged) & 77.3 & 146.7 & 56.7 & 145.7 \\
native node-score progress          & 76.0 & 147.9 & 55.3 & 146.8 \\
judge progress charged to ledger    & 77.3 & 151.2 & 56.7 & 149.6 \\
\bottomrule
\end{tabular}
\caption{Progress variants over five seeds. Accuracy (\%) and cost (cents/task).}
\label{tab:progress-ablation}
\end{table}

\subsection{Discount sensitivity}
Increasing $\gamma$ raises the weight of late scores. From $\gamma=0.25$ to $1$, accuracy increases by $1.2$, $1.1$ and $0.5$ points on AppWorld, MuSiQue and MCP-Universe, respectively (Table~\ref{tab:gamma-sens}).
\begin{table}[!htbp]
\centering
\begin{tabular}{l cc cc cc}
\toprule
& \multicolumn{2}{c}{AppWorld} & \multicolumn{2}{c}{MuSiQue} & \multicolumn{2}{c}{MCP-Universe} \\
\cmidrule(lr){2-3}\cmidrule(lr){4-5}\cmidrule(lr){6-7}
$\gamma$ & Acc & Cost & Acc & Cost & Acc & Cost \\
\midrule
$0.25$        & 76.4 & 141.0 & 55.9 & 140.0 & 57.1 & 452.0 \\
$0.5$ (base)  & 77.3 & 146.7 & 56.7 & 145.7 & 57.5 & 464.9 \\
$1.0$         & 77.6 & 153.0 & 57.0 & 151.0 & 57.6 & 473.0 \\
\bottomrule
\end{tabular}
\caption{Sensitivity to the depth discount. Accuracy (\%) and cost (cents/task).}
\label{tab:gamma-sens}
\end{table}

\end{document}